\documentclass{article}
\usepackage[T1]{fontenc}
\usepackage{collas2026_conference,times}
\usepackage{array,booktabs,amsmath,amsfonts,graphicx,hyperref}
\newtheorem{proposition}{Proposition}
\hypersetup{colorlinks=true,citecolor=blue,urlcolor=blue,linkcolor=black,pdfauthor={Haosen Wu and Chenghao Huang},pdftitle={Glial-MoE: Learnable Expert Maintenance for Continual Mixture-of-Experts}}
\preprintcopy
\title{Glial-MoE: Learnable Expert Maintenance for Continual Mixture-of-Experts}
\author{Haosen Wu\\
{\normalfont\small\href{mailto:haosenwu@usc.edu}{\texttt{haosenwu@usc.edu}}}
\And
Chenghao Huang\\
{\normalfont\small\href{mailto:chuang5@alumni.cmu.edu}{\texttt{chuang5@alumni.cmu.edu}}}}
\begin{document}
\maketitle

\begin{abstract}
When a domain returns, can a controller preserve useful experts by changing how they are updated? We train controllers by trying alternative actions at copies of the same optimizer checkpoint on identical future examples. In a four-expert digit classifier, matching states to outcomes mainly helped a protection-and-reset controller avoid actions worse than ordinary updates. With Split and Merge available, changing who made later decisions reversed the average ranking of two first actions. A three-action controller beat tuned SGD by 0.89 percentage points at equal update count, then fell behind by 0.70 points when ordinary updates received comparable CPU time. In a pretrained sparse language model, ordinary AdamW reduced loss on an absent domain by 0.00078 nats per token on average, although loss rose on 12 of 24 streams (three scoring documents per domain). We replayed all nine pairs of updates to the busiest expert adapters during the two intervening domains. On the full 18-document panels, choosing each stream's best path in hindsight lowered old-domain loss by 0.000340 nats per token relative to AdamW, at a mean cost to both incoming domains. Paths chosen on separate documents showed no clear retention gain. Requiring both incoming domains to match or beat AdamW on each stream left a hindsight gain of 0.000082 nats per token on the old domain. The mean reduction in measured loss increases was only 0.000008 nats per token.
\end{abstract}

\section{Introduction}
An expert that receives little traffic today may be needed when a familiar domain returns. A continually trained mixture with a fixed number of slots can leave that expert alone, protect its weights, or reclaim its slot. Which choice helps? A controller that learns to avoid costly resets can outperform a maintenance rule even if ordinary gradient updates would have achieved the same accuracy. To judge what the controller has learned, we need to know what would have happened if it had acted differently at the same moment.

At a checkpoint, Glial-MoE copies the learner, applies a different action to each copy, and trains the copies on identical future examples. Their outcomes supply an action-specific label. The controller uses diagnostics available at the checkpoint to predict those labels. We then freeze the controller and let it make its own decisions on new streams. Learning action values from simulated continuations has precedents in approximate policy iteration and learning to search \citep{rollout,lols}. Our contribution is an experimental account of what these labels teach a controller managing a fixed pool of experts, and when that information improves the learning trajectory.

We first ask what the current state contributes. In a linear mixture that can protect or clear a slot, shuffling action outcomes among learners at the same training stage makes the resulting controller worse. At shared checkpoints, nearly all of the measured two-window benefit of correctly paired labels comes from avoiding harmful actions (Section~\ref{sec:identification}). A second test follows the states actually reached by a controller with four available actions. Its choices yield little advantage over ordinary updates at the two-window endpoint, yet their effects on accuracy accumulate in later windows (Section~\ref{sec:reached}).

If maintenance has delayed consequences, who chooses the intervening actions matters. Replaying the same first decisions under ordinary training or further maintenance reverses their average ranking in the four-action linear learner. We then change the source labels and evaluate freshly trained controllers (Section~\ref{sec:horizon-new}). We vary the architecture, action menu and image split to test how far this finding transfers. Section~\ref{sec:cost} gives ordinary SGD the same online time as a three-action linear controller. In a pretrained sparse language model we follow the first text domain through its absence and return, then replay every sequence of actions available before its return to measure the trade-off between retaining the first domain and learning the intervening ones (Section~\ref{sec:sparse}). Appendix~\ref{app:map} identifies the learner, source objective and comparator for each digit result.

\section{Replaying maintenance decisions in a digit classifier}\label{sec:learner}
The predictor learns to classify digits, and a second network learns when to intervene in that training. In the reference classifier, four linear experts map each input $x$ to class logits. A softmax router assigns weights $g_e(x)$, and the predictor returns $\mathrm{softmax}(\sum_e g_e(x)W_e^\top x)$. All four experts run on each input. SGD updates the predictor on labeled examples. A separate maintenance controller acts once per window of sixteen updates. Before the first update, it inspects the first minibatch and the learner's running expert usage. Its ten diagnostics summarize current and replay losses, routing mass, similarity between expert outputs, and agreement between current and replay gradients. These measurements use training labels. Domain identifiers and held-out accuracy remain hidden.

\paragraph{What the controller can change.}
A network with 24 tanh hidden units scores the available action types. The current diagnostics determine which slots each action would affect. \textbf{Keep} runs ordinary SGD for the window. \textbf{Protect} freezes the expert whose current and replay gradients have the smallest cosine similarity. For example, if current and replay examples push one expert in opposite directions, Protect can leave that expert's weights intact while the router and other experts continue learning. \textbf{Split} copies the expert with the most current traffic into the other slot with the lowest running usage, dividing the original expert's unnormalized routing mass equally between the copies. \textbf{Merge} averages the weights and router columns of the two experts with the most similar output logits. It then zeros the vacated slot and its router column. Its resulting zero router logit still contributes unit unnormalized mass. The three-action alternative offers Keep, Protect and Reset. Reset clears the least-used linear expert, its router column and its usage history. Continual backpropagation reinitializes low-utility units to sustain plasticity \citep{dohare2024plasticity}. Here the unit of reuse is a whole expert slot. Branching measures what clearing it gains or costs relative to ordinary training at the same checkpoint. We train each controller with the actions it can use (Appendix~\ref{app:details}).

\paragraph{How an action gets a training label.}
At a source checkpoint $s$ in window $t$, we copy the predictor once for each candidate action. Each copy takes its assigned action on the same data for window $t$, then uses ordinary SGD for window $t+1$ if it exists. The label $q_a(s)$ is held-out accuracy at that endpoint, averaged equally across domains seen so far. We subtract the mean of the candidate scores at each state and train the controller to predict the resulting differences. A uniform random choice advances the source learner to its next checkpoint. At deployment the controller's weights are frozen. It selects its highest-scoring action from the current diagnostics and repeats this decision on its own subsequent states. Section~\ref{sec:horizon-new} varies both the endpoint used for the label and the policy that acts on a branch after the initial decision.

Trying alternatives under a fixed continuation follows rollout-based policy improvement \citep{rollout}. Here the decisions concern an expert pool of fixed size. Related approaches learn architectural expansion \citep{rcl}, modulate plasticity \citep{anml}, allocate a budget across LoRA experts \citep{dmole}, or merge experts using routing frequency \citep{park}. In CP-MoE, a transient expert guides new task knowledge into stable experts and helps identify historical parameters to protect during merging \citep{liu2026cpmoe}. Our branches measure the marginal effect of an intervention over ordinary updates from the same optimizer state. Table~\ref{tab:prior} compares their decision variables and feedback.

\paragraph{Streams and deployment scores.}
Each digit domain uses one fixed permutation of the 64 pixel positions for all images, preserving the class labels \citep{digits}. Source streams visit four domains twice over eight windows. Each target stream visits six new domains three times over eighteen windows. Domain visits and maintenance opportunities begin together in these digit experiments. A minibatch contains 24 current examples and eight replay examples drawn from a 96-example reservoir once it contains data. Original images are partitioned before any permutation. The source, validation and target stages use disjoint training/scoring pools of 500/190, 280/130 and 410/287 images, respectively.

At the end of window $j$, $A_j$ averages held-out accuracy across the domains seen by that point. The deployment score $\bar A=T^{-1}\sum_{j=1}^T A_j$ gives each of the $T$ windows equal weight. Most linear comparisons pair policies on the same target streams across six independently collected source banks and controller initializations. Pointwise 95\% intervals resample fits and whole streams separately, retaining paired observations and averaging label shuffles within fit. The intervals condition on the image assignments and validation data used in each experiment and are unadjusted for multiple comparisons. Appendix~\ref{app:map} identifies the digit controller and comparator used for each result. Appendix~\ref{app:sparse} gives the separate language-model protocol.

\section{What does state-matched supervision buy?}\label{sec:identification}
\subsection{Separate state information from progress through the stream}\label{sec:labels}
A controller can learn that an action usually pays off early in training without learning which expert mixture would benefit from it. We preserve the first opportunity while removing the second. At each of the eight source windows, every state receives another trajectory's complete vector of four action returns. This reassignment preserves the distribution of returns and the trade-offs between actions at each window. We train four controls per source bank with independent reassignments and the same network initialization. At deployment every controller observes and acts on its own learner.

On 320 checkpoints from forty independent source-family streams, pairing the labels with the states that produced them raised the probability of selecting a highest-return action from 37.7\% to 47.6\%. On sixteen new six-domain streams it raised mean deployment accuracy by 2.37 points [1.59, 3.09]. A controller can earn such a gain by avoiding bad interventions. To see how much it earns that way, we need the outcome of ordinary training at those same checkpoints.

\subsection{Does pairing help find profitable actions or avoid damaging ones?}
Suppose two proposed actions finish one and three points below Keep. Choosing the first gains two points over the second. Both still lose accuracy relative to ordinary training. To distinguish these cases, let $d=q_a-q_{\rm Keep}$ for the action chosen by a frozen selector. Its advantage splits exactly into $\min(d,0)+\max(d,0)$. Subtract the shuffled selector's two terms from the paired selector's terms on the same checkpoints. The first difference measures the reduction in below-Keep losses. The second measures the additional return above Keep.

To put different action menus on common ground, we first follow the paired Keep/Protect policy through 64 new streams. At every reached state we branch all four ways, exposing binary and four-action selectors to the same history, future batches and scoring images. In a separate deployment comparison each policy makes its own sequence of decisions. We pair source and target seeds across menus. Changing the menu also changes which states a source learner can visit.

\begin{table}[ht]\centering\small
\caption{Linear experts trained on two-window outcomes with ordinary-SGD continuation. Values are paired minus within-phase shuffled, in points [95\% interval]. The first two menus share binary-policy checkpoints and target streams. Reset is evaluated on its own states and a separate 64-stream panel.}\label{tab:menus}
\begin{tabular}{llrr}\toprule Rate & Permitted choices & Local branch score & Deployed stream score\\\midrule
1$\times$ & Keep/Protect & +0.01 [-0.02, +0.04] & +0.19 [-0.11, +0.47] \\
1$\times$ & Four actions & +0.33 [+0.24, +0.43] & +2.38 [+1.74, +3.02] \\
1$\times$ & Keep/Protect/Reset & +0.17 [+0.08, +0.28] & +1.07 [+0.70, +1.48] \\\midrule
2$\times$ & Keep/Protect & +0.01 [-0.01, +0.04] & +0.05 [-0.12, +0.23] \\
2$\times$ & Four actions & +0.84 [+0.56, +1.12] & +2.65 [+1.77, +3.48] \\
2$\times$ & Keep/Protect/Reset & +0.35 [+0.20, +0.56] & +1.71 [+1.15, +2.38] \\\bottomrule\end{tabular}\end{table}

At twice the base learning rate, state-matched labels gain 0.84 points over shuffled labels for the four-action selector and 0.01 for Keep/Protect at shared checkpoints. The paired difference is 0.83 [0.54, 1.11]. Of the four-action gain, 0.81 points come from reducing below-Keep losses. The choice of comparison matters for the binary learner too. At the base rate it beats Always Keep by 1.71 points and Always Protect by 1.07, yet gains only 0.19 [$-0.11$, 0.47] over shuffled supervision.

\paragraph{Replacing one expert without copying.}
A third learner can Keep, Protect or clear the weights, router column and traffic accumulator of its least-used expert. We trained it from scratch with this menu and reserved another 64 target streams. At the doubled rate all six fits favor correctly paired labels, with a mean stream gain of 1.71 points [1.15, 2.38]. At the paired selector's own checkpoints its two-window gain over the shuffled selectors is 0.350 [0.198, 0.565]. To check the attribution, we classify a branch as above or below Keep on one class-stratified half of the raw images, score it on the other half, then swap the roles. Transformed copies of one original image always stay together. The below-Keep contribution is 0.348 [0.191, 0.559] points and the above-Keep contribution is 0.002 [$-0.027$, 0.028].

The paired and shuffled selectors reset on 19.85\% and 28.26\% of these checkpoints. Reassigning their chosen action types across streams at the same window attributes 0.169 points of the branch gain to how often they choose each action. Assigning those actions to particular states accounts for another 0.182 [0.109, 0.255]. The paired selector itself averages $-0.002$ points [$-0.062$, 0.057] relative to Keep.

\paragraph{Which diagnostics help assign actions to states?}
We refit simple linear action-value predictors on the same three-action source banks. At 2,176 nonterminal checkpoints on 128 new streams, each predictor recommends an action under the same randomly generated history. Compare its choice with another stream's choice at the same window, keeping the action frequencies fixed. Using all ten diagnostics improves two-window accuracy by 0.268 points [0.205, 0.331] through this assignment. Using only five routing and traffic measurements gives 0.229 [0.168, 0.290]. Removing these five from the full predictor costs 0.235 [0.163, 0.311]. The full predictor's chosen action still averages $-0.049$ points [$-0.180$, 0.075] against Keep. Routing thus helps predict \emph{where} an action works better in this learner. The measurements are correlated, and one uses the conflict-selected expert, limiting attribution to any single signal (Appendix~\ref{app:map}).

\section{Which opportunities does the deployed controller capture?}\label{sec:reached}
\subsection{Try all four actions at a reached checkpoint}
Suppose the controller chooses Split. From copies of that same checkpoint we can ask how its choice compares with Keep, and how much a better choice could have gained. We do this at all 17 nonterminal decisions on 64 new six-domain streams for each of six frozen controllers, giving 6,528 checkpoints per learning-rate regime. Each branch takes its assigned action, learns for one window, then uses ordinary SGD for one further window on the same minibatches as its peers. We score all seen domains at this second endpoint. The deployed controller never sees these branch outcomes.

Write $q_a$ for the two-window accuracy of action $a$ at one checkpoint. The best observed branch's gain over Keep is the available \emph{opportunity}. The gap between that branch and the controller's choice $\pi(s)$ is the \emph{selection loss}. Their difference is the gain the controller actually captures:
\[
 q_{\pi(s)}-q_{\rm Keep}=
 \underbrace{(\max_a q_a-q_{\rm Keep})}_{\text{opportunity}}-
 \underbrace{(\max_a q_a-q_{\pi(s)})}_{\text{selection loss}}.
\]
Choosing and scoring the best branch on the same finite image set can inflate its estimated value. For Figure~\ref{fig:decision}A, we rank actions on half $A$ of the original image IDs and score on half $B$, keeping all transformed views of an image together. Let $H_A$ contain the actions tied for first on $A$, and let $r_B=|H_A|^{-1}\sum_{a\in H_A}q^B_a$. The \emph{reference gain} is $r_B-q^B_{\rm Keep}$ and the \emph{reference gap} is $r_B-q^B_{\pi(s)}$. Their difference is the controller's gain on $B$. Either term can be negative because the ranking can change between halves. We exchange $A$ and $B$, weight the two directions by scoring-half size, and average over seven balanced splits and the 17 decisions per stream.

At the individually selected learning rates, this disjoint-image reference gains 0.57 points [0.50, 0.65] over Keep. The controller finishes 0.62 points [0.50, 0.76] below that reference. Its chosen action therefore scores $-0.05$ points [$-0.18$, 0.08] relative to ordinary updates at the same checkpoint (Figure~\ref{fig:decision}A). A different sequence of later decisions can still change the stream outcome.

\subsection{Follow the consequences to the end of the stream}
Each two-window comparison ends while the learner still has more domains to encounter. To measure what happens later, we compare policies that hand control to ordinary SGD at successive points in the stream. For example, both policies might take the first three learned decisions, then differ on the fourth, then both use ordinary SGD for every remaining update. Every subsequent difference in their predictions follows from that one decision and its interaction with the later updates.

Formally, $H_k$ takes the first $k$ controller decisions and uses Keep thereafter. For zero-indexed intervention $t$ and score window $j$, let $D_{tj}=A_j(H_{t+1})-A_j(H_t)$. Summing the adjacent differences cancels every intermediate policy, leaving the fully learned trajectory minus the all-Keep trajectory:
\[
 \bar A(H_T)-\bar A(H_0)=\frac{1}{T}\sum_{t=0}^{T-1}\sum_{j=t}^{T-1}D_{tj}.
\]
For nonterminal decisions, $D_{t,t+1}$ recovers the two-window chosen-minus-Keep comparison. Independent implementations agreed at all 13,056 nonterminal decisions across both rate regimes.

\begin{figure}[ht]\centering\includegraphics[width=.98\linewidth]{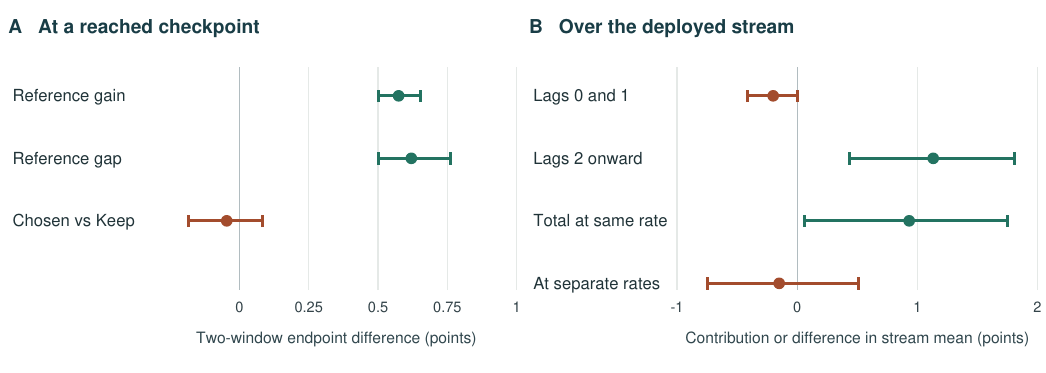}
\caption{Four-action linear controllers trained on two-window labels with ordinary-SGD continuation. Six fits deploy on the same 64 six-domain streams. Panel A ranks branch outcomes on different images from those used to score the reference gain and gap. In B, the first two rows sum to the third. The fourth allows ordinary SGD its separately selected rate. Bars give pointwise crossed 95\% intervals.}\label{fig:decision}\end{figure}
At the selected controller rates, the intervention window and the next together contribute $-0.20$ points [$-0.42$, 0.00] to stream accuracy. Later windows contribute $+1.13$ [0.44, 1.81], bringing the total to $+0.93$ [0.06, 1.75] over ordinary SGD at the same rate (Figure~\ref{fig:decision}). At the base rate the corresponding contributions are $-0.29$ and $+1.96$ points. All contributions use the same denominator of eighteen scored windows. The early and late contributions depend on this particular order of policy replacement. Each compares one more learned decision after the same learned prefix, with ordinary SGD throughout the remaining windows. Section~\ref{sec:horizon-new} changes who makes those later decisions.

\paragraph{Allow ordinary SGD to select its own rate.}
We refitted each controller at every candidate rate and selected its rate on source-family validation streams. Three fits chose $1.5\times$ and three chose $2\times$. Always Keep and Always Protect both chose $2\times$, the upper endpoint of the shared seven-value grid. Giving ordinary SGD its chosen rate increases its score by 1.08 points [0.32, 1.98] over the matched-rate comparison. The resulting controller-minus-SGD difference is $-0.15$ [$-0.75$, 0.51] on these 64 streams and was $-0.92$ [$-1.68$, $-0.09$] on an earlier sixteen-stream panel. The larger panel remains compatible with a modest gain or loss under this search budget.

The same four-action learner also outscored a tuned threshold rule by 2.63 points [1.15, 3.98] on the earlier sixteen-stream panel. Its difference from independently tuned Always Protect was 0.02 [$-0.87$, 0.91]. A gain over a rule can coexist with competitive performance from a simple constant action.

\section{Who acts after the decision being scored?}\label{sec:horizon-new}
Figure~\ref{fig:decision} shows that some consequences emerge after the controller's two-window training horizon. A natural response is to train it to look further ahead. This requires two choices. Which future accuracy should an action be judged by? Who chooses the actions taken before that accuracy is measured?

\paragraph{Score the same branches at different times.}
We kept every source checkpoint, first action, future minibatch and controller initialization fixed. After the first action, every branch continued with ordinary SGD. One controller learned to predict accuracy at the second window, one the mean over the remaining windows, and one the final window alone. At twice the base learning rate, the suffix-mean and two-window controllers chose different actions at 33\% of common nonterminal target checkpoints reached by ordinary SGD. Yet the difference between their deployed stream scores was $-0.07$ points [$-0.47$, 0.41]. Choosing each controller's rate on source validation gave $-0.32$ [$-0.99$, 0.31] on 96 six-domain streams. The final-window controller had a larger deficit at the doubled rate, trailing the two-window controller by 1.44 points [1.04, 1.84].

\paragraph{Replay a pair of first actions under different futures.}
At each nonterminal state reached by the final-window controller, we recorded its recommendation and the two-window controller's. We applied each choice to a copy of the same learner. Under subsequent ordinary SGD, the final-window controller's choice improved final accuracy by 0.091 points [0.030, 0.145] over the other choice, on average. When the frozen two-window controller chose later actions on each copy, the same first-action comparison gave $-0.049$ [$-0.088$, $-0.006$]. Holding the incoming states, first actions and data fixed, the change in continuation shifted their average difference by $-0.140$ points [$-0.190$, $-0.088$]. Replaying successive decisions under the latter continuation also recovers the complete 1.44-point deployment gap (Appendix~\ref{app:newhorizons}).

\begin{figure}[ht]\centering\includegraphics[width=.98\linewidth]{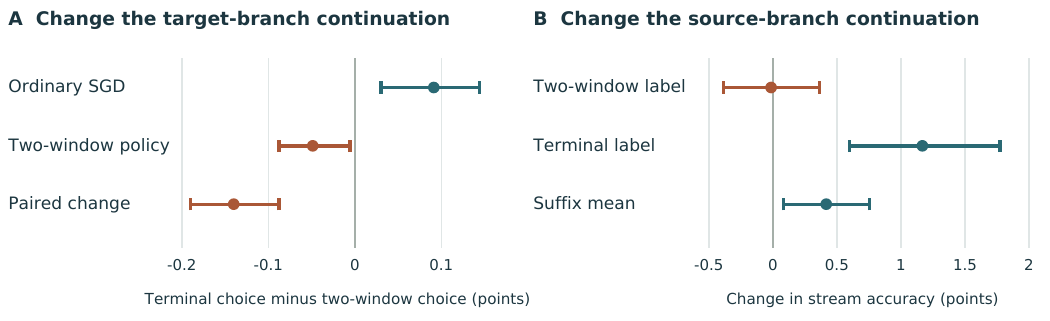}
\caption{Four-action linear experts under ordinary-SGD and teacher continuation. Left, mean final accuracy difference between the two controllers' first choices, averaged over shared target checkpoints under each continuation. Right, we change the source continuation, refit the student, and measure mean accuracy across a fresh 96-stream deployment panel. Both panels use six source fits at the doubled learning rate. The units are percentage points, with a separate horizontal scale for each outcome.}\label{fig:future}\end{figure}

\paragraph{Change the source simulation.}
We then let a frozen two-window teacher choose later actions while generating source labels. Each newly fitted student acted on its own at deployment. At the prespecified doubled rate, the final-window student's mean stream score rose from 78.13\% to 79.30\% on 96 fresh streams, an improvement of 1.17 points [0.60, 1.77]. All six fits improved on the stream average. At the final target window alone the gain was 0.32 points [$-0.53$, 1.15]. The same change gave $-0.01$ [$-0.38$, 0.37] for a two-window student. The difference between these effects was 1.18 [0.47, 1.93]. At the base rate the final-window student gained 0.21 points [$-0.28$, 0.72]. Even after the improvement at the doubled rate, its difference from same-rate ordinary SGD was $-0.28$ [$-0.77$, 0.19].

\paragraph{Does the teacher have to react to each branch?}
We trained six new teachers and their students on separate source streams. On 128 fresh target streams, using a responsive teacher in place of ordinary SGD to label the final window again improved the student's stream accuracy, by 0.66 points [0.17, 1.12]. We then kept the actions a teacher takes over time but reassigned entire sequences between source streams. The responsive teacher gained 0.531 points over this control [$-0.003$, 0.992]. Replaying the same stream's teacher sequence after an initial Keep gave a closer comparison. Letting the teacher react to each alternative first action changed the resulting student's score by $-0.16$ points [$-0.78$, 0.38]. On this image partition, students benefited from labels generated under maintenance. The comparison with the Keep-first schedule leaves open whether the teacher needs to react to each branch. The teacher generates the source labels and the student chooses its own later actions during deployment.

We also changed the assignment of original digit images to source and target pools, refitting six controllers on each of four new assignments. The final-window student's improvement from using its bank's teacher averaged 0.25 points [$-0.13$, 0.62], with individual split estimates from $-0.16$ to 0.48. Those assignments share a corpus and are averaged as a fixed set. Figure~\ref{fig:continuation-controls} gives the individual estimates and the schedule comparisons.

\section{How do the expert architecture and the action menu interact?}\label{sec:relu-transfer}
\paragraph{An added reset can offer little opportunity.}
We replaced each linear expert with a width-64 ReLU network. To reset a slot, we clear its output matrix and router column, retaining its hidden layer so new output weights can grow. The immediate effect on the selected expert's logits matches that of the linear reset. At the doubled rate the linear learner benefited from state-matched labels by 1.71 points over within-stage reassignment. For the ReLU mixture the corresponding changes across four digit partitions ranged from $-0.10$ to $-0.05$ points.

Why was there so little gain? An output reset scored below Keep on 81--84\% of the common two-window checkpoints. Shuffled-label controllers already reset in fewer than 2\% of deployment windows. On a further 1,024 streams, we ranked actions on one half of the scoring images and evaluated the selected action on the other. Adding Reset to Keep and Protect improved the best available choice by just 0.029 points [0.022, 0.036] at those states. A controller can recognize damaging resets and still have few profitable chances to use one (Appendix~\ref{app:relu-transfer}).

\paragraph{Changing the experts while holding the action menu fixed.}
Section~\ref{sec:horizon-new} found that a linear controller trained on terminal outcomes benefited from simulating future decisions with a frozen teacher. To test where that result transfers, we crossed expert architecture with two action menus. Each cell used six independent teacher--student bank pairs. Each pair produced four students, one per training label and continuation. Stream draws and the controller-fitting procedure were matched across cells. Each student acted on its own trajectory. The table asks how much more changing the continuation helped the terminal-trained student than the two-window student.

\begin{table}[htbp]\centering\small
\caption{Extra benefit of using a teacher to score terminal versus two-window labels. Each entry subtracts the two-window student's teacher-minus-ordinary-SGD change from the terminal student's change in deployed stream accuracy (percentage points). All four cells share 128 new streams and six paired fits at the doubled rate for each learner. Brackets give pointwise 95\% paired intervals.}\label{tab:bridge-factorial}
\begin{tabular}{lcc}\toprule
Experts & Keep, Protect, Reset & Keep, Protect, Split, Merge \\ \midrule
Linear & $+0.21$ [$-0.05$, 0.48] & $+0.60$ [0.26, 0.93] \\
ReLU   & $+0.06$ [$-0.03$, 0.15] & $-0.34$ [$-0.61$, $-0.09$] \\
\bottomrule\end{tabular}
\end{table}

The prespecified primary comparison used three actions. The linear-minus-ReLU difference was 0.16 points [$-0.10$, 0.43]. The secondary contrast, in which Merge clears both layers of the released ReLU expert, was 0.94 [0.52, 1.37]. In the latter menu, teacher continuation improved the linear terminal-trained student by 1.17 points and the two-window student by 0.57. With ReLU experts the corresponding changes were $-0.12$ and $+0.22$. On two other panels the four-action architecture contrast had the same direction but wider intervals spanning zero. These results locate the clearest difference in the tested Split/Merge system. ReLU Merge averages expert parameters, which can change the surviving function and the released slot's ability to learn. We retrained both teachers and students on source streams with a Merge that retained the released expert's hidden weights. We then deployed the students on a separate panel of 96 target streams. Its output began learning again after the first SGD step in 1,014 of 1,014 selected Merges. With both layers cleared, this happened in zero of 1,426. The change in the continuation contrast was $-0.19$ points [$-0.62$, 0.21]. Thus the operator determines whether a slot can recover. The data leave its contribution to the architecture contrast uncertain (Appendix~\ref{app:bridge}).

\section{Does maintenance earn its online cost?}\label{sec:cost}
A maintenance decision can improve the next sixteen updates and still cost enough time for ordinary SGD to catch up. We tested both possibilities with the linear Keep/Protect/Reset controller trained on final-window outcomes under a frozen teacher. The controller and ordinary SGD each selected twice the base learning rate from four candidates on 32 source-family validation streams. At sixteen updates per window, the controller gained 1.00 accuracy point [0.63, 1.33] over ordinary SGD on 128 new six-domain streams.

We then used eight separate source-family streams to measure how many ordinary updates fit the controller's online time. Of eight candidate workloads, nineteen was the largest that fit. The three extra steps reused minibatches already available in the window. Ordinary SGD again selected twice the base learning rate at this workload. We froze these choices before evaluating a further 96 streams.

\begin{table}[htbp]\centering\small
\caption{Linear Keep/Protect/Reset student trained on terminal labels under frozen-teacher continuation, compared with ordinary SGD on the same 96 streams. Accuracy averages performance on all domains seen so far at eighteen window ends. The last column gives the controller's paired advantage over each comparator in percentage points, with pointwise 95\% intervals across six fits and whole streams.}\label{tab:maintenance-cost}
\begin{tabular}{lrrl}\toprule
Method & Updates/window & Accuracy (\%) & Controller advantage \\ \midrule
Learned maintenance & 16 & 80.63 & Reference \\
Ordinary SGD & 16 & 79.74 & $+0.89$ [0.50, 1.28] \\
Ordinary SGD & 19 & 81.32 & $-0.70$ [$-1.11$, $-0.28$] \\
\bottomrule\end{tabular}
\end{table}

On sixteen separate target streams, we timed whole trajectories on one pinned CPU core in six randomized, interleaved rounds. Maintenance took a median 1.184 ms per window (interquartile range 1.183--1.186), and nineteen ordinary updates took 1.178 ms (1.177--1.186). These quartiles describe the six round means. The measurements exclude held-out scoring and offline controller training. At comparable online time on this implementation, the three additional ordinary updates more than offset the controller's advantage at a common update count (Appendix~\ref{app:bridge}).

\section{Can protecting a routed expert help a language model?}\label{sec:sparse}
An expert that carries much of the traffic in one text domain may be useful when that domain returns. We tested this idea on OLMoE-1B-7B \citep{olmoe}, which routes each token to eight of the 64 experts in its final block. We added a trainable rank-eight residual to each of those experts. All pretrained weights, including the router, stayed fixed. The streams contained Python modules, Kubernetes documentation and short fiction. Each followed the order $A,B,C,A$, where the letters denote the roles of the three domains in that stream.

In multilingual adaptation, \citet{khandelwal2026routing} use late-layer routing patterns to select shared and language-specific experts for further training. Here we test whether adapters that carried the most traffic on the departing domain benefit from smaller updates on the next one. Each stream began with ordinary AdamW updates \citep{loshchilov2019adamw}. At the three subsequent boundaries, the policy could change how strongly to update the sixteen expert adapters that had carried the most traffic in the preceding segment. \emph{Keep} applied ordinary AdamW. \emph{Half} halved the selected adapters' parameter updates. \emph{Protect} froze their parameters, moments and step counters for the segment. For a given stream the routing summaries and segment index are identical under every action history. The policy can respond to a change in text, but it cannot observe how its own earlier decisions changed the adapters or their losses.

Each protocol used three controller fits, disjoint documents for source training, validation and deployment, and 24 paired target streams. In the first protocol, four updates per segment gave 16 updates per stream. Every policy selected the lowest candidate learning rate. Before measuring the longer protocol we expanded the rate grid downwards, used more training crops per document, drew fresh streams and increased exposure to 32 updates per segment. All policies again chose the lowest candidate. Table~\ref{tab:lm} compares policies within each protocol.

\paragraph{What did the adapters learn?}
In the 128-update protocol, ordinary adaptation improved stream-average loss by 0.00254 nats per token relative to the frozen model. A controller trained on terminal outcomes beat fixed Protect, but its loss exceeded ordinary AdamW's by 0.00038 nats per token. Shuffling its source labels within stage produced a similar deployment score. The digit result on the value of pairing a state with its own outcomes thus has no clear counterpart here.

\begin{table}[htbp]\centering\small
\caption{OLMoE expert-adapter deployment. Positive values favor the first named policy. Values are differences in stream-average loss in thousandths of a nat per predicted token. Each column has three source fits and 24 paired streams. Pointwise 95\% intervals resample fitted policies and streams, conditional on the document pools.}\label{tab:lm}
\begin{tabular}{@{}lcc@{}}\toprule
Comparison & 16 updates & 128 updates \\ \midrule
Ordinary adaptation over frozen weights & $-0.08$ [-1.02, +0.93] & $+2.54$ [+1.62, +3.52] \\
Learned over ordinary adaptation & $+0.12$ [-0.10, +0.35] & $-0.38$ [-0.66, -0.18] \\
Learned over fixed Protect & $-0.17$ [-0.40, +0.04] & $+0.35$ [+0.10, +0.68] \\
Learned over shuffled supervision & $0.00$ [-0.14, +0.13] & $-0.04$ [-0.20, +0.09] \\
\bottomrule\end{tabular}
\end{table}

\paragraph{Did ordinary adaptation forget the first domain before returning to it?}
Let $L_A(j)$ be the mean token loss on the same held-out documents from domain $A$ after segment $j$. We measure $F_A=L_A(3)-L_A(1)$ from the end of the first visit through the end of $C$, just before $A$ returns. This is a loss-based measure of backward transfer \citep{lopezpaz2017gem}. Positive $F_A$ means forgetting and negative $F_A$ means improvement during the absence. At 128 updates, the first visit to $A$ reduced its loss by 2.09 thousandths of a nat per token on average [0.68, 3.73]. During training on $B$ and $C$, ordinary AdamW's loss on $A$ fell by a further 0.78 on average ($F_A=-0.78$, pointwise 95\% interval [$-1.54$, $-0.04$]). Revisiting $A$ reduced its loss by another 2.71 [1.21, 4.23] on average. Twelve of 24 streams had worsened during the absence. On return, ten of those twelve improved, and nine regained or surpassed their first-visit performance.

\begin{figure}[htbp]\centering\includegraphics[width=.99\linewidth]{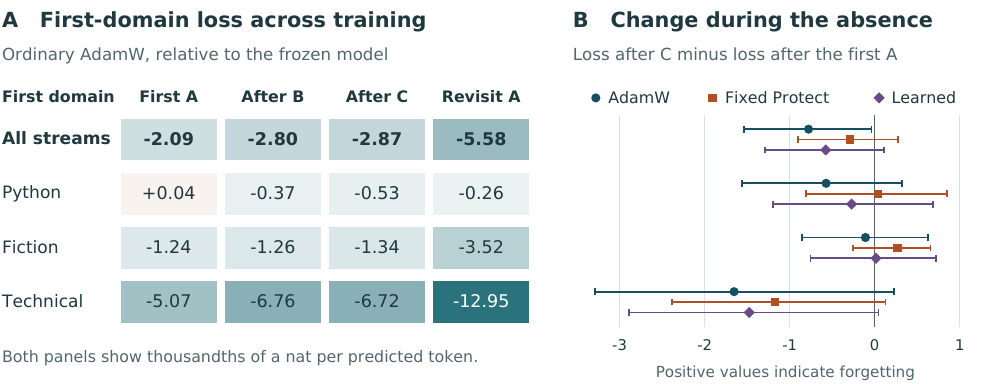}
\caption{Loss on the first text domain throughout 128 updates. Left, ordinary AdamW's loss relative to the frozen model on the same three scoring documents for the first domain in each stream, evaluated at each segment end. Right, the paired change from the end of the first visit to just before the return. Positive values on the right indicate forgetting. Each domain begins eight streams. The pooled row gives equal weight to all 24. Intervals are pointwise and conditional on the sampled document pools.}\label{fig:retention}
\end{figure}

Fixed Protect gave $F_A=-0.29$ and the learned policy gave $-0.58$ in the same units. In paired comparisons, their changes in $F_A$ relative to ordinary AdamW were $+0.49$ [0.07, 0.89] and $+0.20$ [$-0.16$, 0.58], respectively. Protection therefore faced little evidence of a systematic old-domain loss increase to prevent, although individual streams did worsen. Figure~\ref{fig:retention} shows how the trajectory depended on which domain was visited first.

\paragraph{How much forgetting could two protective decisions prevent?}
A policy has two chances to protect $A$ before its return. We replayed all nine combinations of Keep, Half and Protect during $B$ and $C$. Every path began immediately after the same 32 ordinary updates on $A$. We measured its gain over ordinary training on $A$ just before the return. We also measured its cost on $B$ at the end of $B$ and on $C$ at the end of $C$. This preserves the distinction between remembering what was learned and continuing to learn the incoming domains.

For each of the 24 streams we selected a path using 18 ranking documents per domain, then scored it on 18 different documents per domain. A second comparison allowed the choice to use the scoring documents themselves. This gives the largest gain these nine paths could deliver on those particular documents. We repeated both selections with the requirement that a path match or beat ordinary training on both incoming domains on the documents used for selection. Keep followed by Keep always qualified. Both selectors use future outcomes, which are unavailable to the deployed controller.

\begin{table}[htbp]\centering\small
\caption{What could protection achieve before the old domain returned? Each row compares its selected path with ordinary AdamW at both decisions. A positive $A$ gain means better retention. A positive $B$ or $C$ cost means worse learning on the incoming domain. Units are thousandths of a nat per token. Brackets give pointwise 95\% intervals over 24 paired streams. All rows are evaluated on the same 18 scoring documents per domain.}\label{tab:lm-paths}
\begin{tabular}{@{}lrrr@{}}\toprule
Path selection & $A$ gain [95\% interval] & $B$ cost & $C$ cost \\ \midrule
\multicolumn{4}{@{}l}{\emph{Select for lowest pre-return loss on $A$}} \\
Selected on ranking documents & $-0.116$ [$-0.273$, $0.055$] & $0.799$ & $0.669$ \\
Best on scoring documents & $0.340$ [$0.219$, $0.469$] & $0.576$ & $0.758$ \\
\addlinespace\multicolumn{4}{@{}l}{\emph{Require both incoming domains to match or beat ordinary training at selection}} \\
Selected on ranking documents & $-0.012$ [$-0.099$, $0.087$] & $-0.008$ & $-0.031$ \\
Best on scoring documents & $0.082$ [$0.033$, $0.139$] & $-0.015$ & $-0.109$ \\
\midrule
Deployed controller & $-0.063$ [$-0.182$, $0.061$] & $0.323$ & $0.460$ \\
\bottomrule\end{tabular}
\end{table}

The best paths on the scoring documents reduced mean loss on $A$ by 0.340 thousandths of a nat per token relative to ordinary training, while increasing loss on $B$ by 0.576 and on $C$ by 0.758 (Table~\ref{tab:lm-paths}). Choosing on separate documents did not recover this advantage. Requiring both incoming domains to do at least as well as ordinary training on each stream reduced the scoring-panel ceiling for $A$ to 0.082. In 14 of 24 streams, no eligible path improved on ordinary training.

On the full scoring panels, ordinary training increased $A$'s loss in seven streams, compared with twelve on the smaller panels in Figure~\ref{fig:retention}. To measure preventable deterioration, we counted only increases and assigned zero to streams whose loss fell. Averaged over all 24 streams, ordinary training incurred 0.146 thousandths of a nat per token on this measure. The hindsight path reduced it by 0.114 [0.034, 0.218] without the two constraints, and by only 0.008 [0.000, 0.020] with them. Thus, even perfect choices on these scoring documents could prevent little of the measured deterioration while preserving both incoming domains' endpoint losses.

The complete two-decision comparison ends before $A$ returns. The full deployment metric in Table~\ref{tab:lm} also includes the return and averages all four segment ends. Appendix~\ref{app:lm-boundaries} measures how changing one action shifts terminal loss under ordinary continuation. In the 128-update deployment, maintenance and ordinary AdamW took 3.165 and 3.158 seconds, respectively. Their loss difference was already present at equal update count.

\paragraph{When would adapter state improve a maintenance decision?}
Fix the distribution of reached checkpoints, the continuation policy and the scoring endpoint. At a switch let $X$ consist of the eight routing statistics and the segment index. Let $Z$ be feedback available before choosing an action, such as a first-moment norm for the selected adapters or the current loss on stored training examples from $A$. For $a\in\mathcal A=\{\mathrm{Keep},\mathrm{Half},\mathrm{Protect}\}$, let $L_a$ be the integrable endpoint loss of the branch taking $a$. In the decision-theoretic comparison of information \citep{blackwell1953}, the minimum expected loss attainable from observations $W$ is
\[
 R(W)=\mathbb E\!\left[\min_{a\in\mathcal A}\mathbb E[L_a\mid W]\right].
\]
\begin{proposition}\label{prop:adapter-information}
Write $m_a(x,z)=\mathbb E[L_a\mid X=x,Z=z]$. Then $R(X,Z)\le R(X)$. Equality holds exactly when, for almost every $x$, there is an action $a_x$ that belongs to $\arg\min_{a\in\mathcal A}m_a(x,z)$ for almost every $z$ under the conditional law of $Z$ given $X=x$.
\end{proposition}

If Keep is optimal at every adapter state compatible with a routing observation, identifying the history more precisely gains nothing there. For a strict gain, suppose that on a set of routing observations of positive probability, $Z$ distinguishes two groups of positive conditional probability. If Keep is uniquely optimal in one group and Protect in the other, then $R(X,Z)<R(X)$. Appendix~\ref{app:adapter-information} proves the criterion, including ties.

The label shuffle in Section~\ref{sec:identification} tests whether a fitted digit controller uses state information. In OLMoE, all three fits saw identical $X$ at both later switches on every target stream, even when their earlier actions differed. On the three-document scoring panels in Table~\ref{tab:lm-boundaries}, the largest mean hindsight gain at any single switch was 0.000275 nats per token over Keep under ordinary continuation. Table~\ref{tab:lm-paths} instead selects a pair of actions for pre-return retention. The value $R(X)-R(X,Z)$ of extra pre-action feedback remains unmeasured. Recording $Z$ before branching would allow selectors fitted with and without it to be compared on fresh streams.

\section{Discussion}
Routing measurements helped a controller assign Keep, Protect and Reset to states of the linear learner. When we held the action frequencies fixed, assigning actions using routing and traffic recovered much of the gain from using all ten diagnostics. Yet nearly all of the two-window improvement over a controller trained with shuffled labels came from avoiding choices that scored below Keep. The paired controller's mean two-window advantage over Keep was essentially zero (Section~\ref{sec:identification}). Evaluating a proposed operator therefore requires asking what ordinary training would have achieved where the controller chose to use it.

Some effects take longer to emerge. In the four-action linear mixture, changing who made subsequent decisions reversed which of two initial choices gave higher average final accuracy. Using a teacher to generate final-window training labels improved deployment on the original image split, including with independently trained teachers and students. Across four new assignments of the same digit images, the terminal student's improvement averaged 0.25 points [$-0.13$, 0.62], and the two-window student's change averaged 0.01. Replaying a teacher's schedule from the same stream left the additional benefit of reacting to each candidate first action unresolved. The controlled comparison identifies a dependence of the first-action ranking on later decisions. The gains from training a student on those decisions varied across the tested image assignments.

The available actions also shaped this result. With Keep, Protect and Reset, the estimated architecture difference in the terminal-versus-two-window benefit of teacher continuation was small and uncertain. When Split and Merge replaced Reset, the terminal student benefited more than the two-window student in the linear mixture, and the ordering reversed in the ReLU mixture on the main panel (Table~\ref{tab:bridge-factorial}). Retaining the released ReLU expert's hidden layer restored gradient-driven learning. Its effect on the difference between the two training endpoints remained uncertain. Each architecture and operator also changes which states the fitted policies reach.

On the 96-stream timing panel, the three-action linear student gained 0.89 points over tuned SGD at sixteen updates per window. Nineteen SGD updates on the same available minibatches took nearly the same online time as sixteen with maintenance and put ordinary training ahead by 0.70 points. This comparison measures the trade-off on one CPU implementation of a small dense classifier. In a deployment with a fixed data supply, updates that reuse available examples belong in the comparison whenever the online budget permits them.

In OLMoE, ordinary AdamW and the controller took nearly equal time. Their small deployment difference led us to ask whether these actions offered much protection in the first place. An old domain can still improve during its absence. Scoring every two-action path before the return revealed that optimizing retention alone could improve its loss, but the best paths on that measure raised mean losses on both incoming domains. Once both incoming domains had to match their own ordinary-training endpoints on each stream, little measured forgetting remained preventable. Even the unconstrained choice failed to deliver a clear retention gain when selection and scoring used different documents.

These results guide a specific design decision. A larger selector operating on the same action menu cannot exceed the measured scoring-panel ceiling under the same two constraints. A more informative change to test here would be which experts are slowed. Their traffic identifies where tokens went, while the sign of their proposed updates' effect on old examples could distinguish harmful updates from helpful ones. Establishing that distinction would require prospective measurements on new streams, a comparison with ordinary replay using the same examples, and accounting for the cost of measuring the updates. The present experiment establishes the trade-off for these final-block adapters, three text domains and validation-selected rate.

\bibliographystyle{collas2026_conference}
\bibliography{references}
\clearpage
\appendix

\section{Guide to the experiments and their comparisons}\label{app:map}
At a shared checkpoint, each candidate starts from the same learner and receives the same subsequent minibatches. In a full deployment, each policy's earlier choices shape its later states. Table~\ref{tab:panel-map} identifies the learning problem behind each digit comparison.

\begin{table}[htbp]\centering\small
\caption{Which trained controller produced each digit result? The endpoint is the accuracy used to label a candidate action at a source checkpoint. The continuation is the policy applied after that action while generating its label. Each trained student makes its own subsequent decisions in deployment.}\label{tab:panel-map}
\setlength{\tabcolsep}{2.8pt}
\begin{tabular}{@{}>{\raggedright\arraybackslash}p{.16\linewidth}>{\raggedright\arraybackslash}p{.20\linewidth}>{\raggedright\arraybackslash}p{.15\linewidth}>{\raggedright\arraybackslash}p{.18\linewidth}>{\raggedright\arraybackslash}p{.23\linewidth}@{}}\toprule
Question & Experts and actions & Label endpoint & Source continuation & Comparison \\ \midrule
State pairing (\S\ref{sec:identification}) & Linear, binary/reset/four & Two windows & Ordinary SGD & Matched or shuffled labels; reassigned actions \\
Delayed effects (\S\ref{sec:reached}) & Linear, four & Two windows & Ordinary SGD & Keep at reached states; learned prefixes \\
Later decisions (\S\ref{sec:horizon-new}) & Linear, four & Two windows, suffix mean, or terminal & Ordinary SGD, teacher, or replayed schedule & Same first actions; refitted students \\
Operator transfer (\S\ref{sec:relu-transfer}) & Linear or ReLU, reset or four & Two windows or terminal & Ordinary SGD or teacher & Menus (128 streams) and ReLU releases (96) \\
Time budget (\S\ref{sec:cost}) & Linear, reset & Terminal & Frozen teacher & Tuned SGD at 16 or 19 updates \\ \bottomrule
\end{tabular}
\end{table}

Here \emph{binary} permits Keep and Protect, \emph{reset} adds Reset, and \emph{four} adds Split and Merge to the binary menu. The source and target seed ranges and exact record names are listed by comparison in the \hyperref[app:materials]{reproduction archive}. The 64-stream prefix study uses four-action controllers. The 96-stream CPU comparison uses a separately fitted three-action student. Their differences cannot be added or attributed to a single change of training label. The language-model protocol uses token loss, a different optimizer and its own source and target document pools (Appendix~\ref{app:sparse}).

\paragraph{Reading the feature comparison.}
Each of six source banks supplies 320 checkpoints. The linear readouts predict centered two-window action outcomes using source-stage intercepts and a ridge penalty of $0.01$ times the checkpoint count. The activity features measure current and replay losses and expert disagreement. Conflict features measure gradient cosines. Routing features measure traffic, including traffic to the slot identified by gradient conflict, so these groups can share information. At 2,176 common nonterminal checkpoints (17 per target stream), we compare each readout's recommendation with other streams' recommendations at the same window. Recomputing the slot on the recipient preserves action frequencies while changing which state receives each action.

\paragraph{Reading the intervals.}
In the four-action disjoint-image reference estimate, every transformed view of an original image stays in the same half when ranking and scoring branches. For deployment comparisons, fit and stream indices are resampled separately, keeping all paired policies and windows together. The four reassigned image partitions reuse the digit corpus. Their average is taken within each fit and stream before resampling. For the compute comparison, separate target streams (227200--227215) measure the realized time budgets on one CPU core.

\section{Training horizons and continuation controls}\label{app:newhorizons}
\subsection{What outcome does a student learn to predict?}
At a source checkpoint, all candidate actions see the same future examples. To obtain a label we must still specify the policy that takes later actions and the window at which to measure accuracy. Write $A_j(a,c)$ for accuracy over seen domains at window $j$ after first action $a$ and continuation $c$. We number windows from 1 through $T$. For a decision at $t$, the two-window label is $A_{\min(t+1,T)}(a,c)$, counting the intervention window as the first. The suffix-mean label averages $A_t$ through $A_T$ and the terminal label uses only $A_T$. We center each vector of labels over the available first actions before fitting. A source stream has eight windows. The recurrent deployment score averages all eighteen target windows, so the student can improve its stream score through early learning as well as retention.

\paragraph{Matched linear controls.}
Each of six banks contained forty four-domain streams with 320 visited source states. At seven learning rates we collected 42 sets of branch histories. The two-window, suffix-mean and final-window readouts used identical initial weights. Each fit selected a learning rate on six source-family validation streams. All six suffix-mean controllers selected $1.5\times$, the two-window controllers split evenly between $1.5\times$ and $2\times$, and plain SGD selected the grid maximum of $2\times$.

On target streams 160000--160095, independently selected suffix-mean and two-window controllers scored 78.79\% and 79.11\%, respectively.

\paragraph{Which decisions explain the terminal student's deficit?}
At the fixed doubled rate on these 96 streams, we compared two hybrids. One uses the terminal-trained policy for its first $k$ decisions and the other uses it for $k+1$. Both then let the original two-window policy act on its own branch. Across all adjacent hybrids, the first two endpoints after an intervention contribute $-0.32$ points and later endpoints contribute $-1.12$, recovering the full deployment difference of $-1.44$. The final-window comparisons in Figure~\ref{fig:future} use the 17 nonterminal intervention occasions.

A new panel (161000--161095) tested the source-side intervention. The two-window policy already trained on a given bank and rate acted as a frozen teacher while generating later source actions. Each fitted student chose its own actions on target streams. With the rate fixed at $2\times$, the terminal student's 1.17-point gain over its ordinary-continuation counterpart averages accuracy over the entire target stream. At the last target window the change was 0.32 [$-0.53$, 1.15]. Its stream difference from the original two-window student was $-0.27$ [$-0.82$, 0.28]. Changing the source continuation for a suffix-mean student gave a 0.42-point gain [0.08, 0.75].

\subsection{Which parts of the linear continuation effect repeat?}
\paragraph{Reassign the raw images.}
We repeated the fixed-$2\times$ experiment on four new assignments of the digit images to source, validation and target pools. A fifth run retained the historical image assignment as an anchor. Each assignment had six fresh source fits, with the same six bank indices and 80 new target stream seeds (260000--260079) across assignments. Teacher and student within a fit used the same source bank. The terminal student's change in stream score after switching the training continuation from ordinary SGD to the teacher was $-0.16$, 0.48, 0.41 and 0.27 points on the four new assignments. Their equally weighted mean was 0.25 [$-0.13$, 0.62]. The corresponding two-window change was 0.01 [$-0.28$, 0.27], giving a difference between effects of 0.24 [$-0.27$, 0.73]. The new-bank estimate on the historical assignment was 0.73 [$-0.12$, 1.54]. The bootstrap carries the matched bank and stream draws through all four assignments. Its interval describes this fixed set of assignments to one corpus.

\paragraph{What does a responsive teacher add to a stored schedule?}
On the historical image assignment we also separated the source data and initializations of six teacher--student pairs. Teachers and students each used forty source streams per bank. Students shared their incoming states, candidate first actions and later examples. We trained students under four source continuations.
\emph{Ordinary} used SGD throughout the remainder.
\emph{Live} queried the frozen teacher on the resulting branch each window.
\emph{Donor} replayed a different stream's complete sequence of teacher action types for the same starting window and initial action.
\emph{Anchored} replayed the teacher sequence from the same stream's Keep-first branch after every candidate first action. All controls selected the actual expert slot from the recipient model's current state. Each of four donor assignments permuted the forty streams without fixed points, preserving the phase-specific action counts and the ordering within each donor sequence. We fitted a student for each donor assignment and averaged those outcomes within fit. The anchored control retains the incoming stream and removes the teacher's opportunity to change its later action types in response to the first action. All students acted autonomously on 128 new streams (220000--220127).

At the fixed doubled rate, the final-window student's live-minus-ordinary gain on the independent student banks was 0.66 points [0.17, 1.12]. Its difference from the same-rate plain learner was $-0.52$ [$-1.03$, $-0.04$]. The final-window-minus-two-window difference between continuation effects was 0.99 [0.23, 1.74]. As a retention check, we measured each domain's drop from its peak to its final accuracy and averaged those drops. Changing the source continuation reduced the final-window student's forgetting by 0.44 points [$-0.25$, 1.11 for the reduction]. This student nevertheless forgot 0.80 points more than same-rate ordinary SGD [0.29, 1.35]. The four donor schedules changed 54.6\% of subsequent source actions on average, while preserving their phase-specific distribution. Reassigning a schedule between streams changed the terminal label's set of maximizing actions at 50.6\% of nonterminal source checkpoints. The schedule manipulation therefore materially changes training labels even though the additional deployment gain of fully responsive supervision remains uncertain.

\begin{figure}[htbp]\centering\includegraphics[width=.98\linewidth]{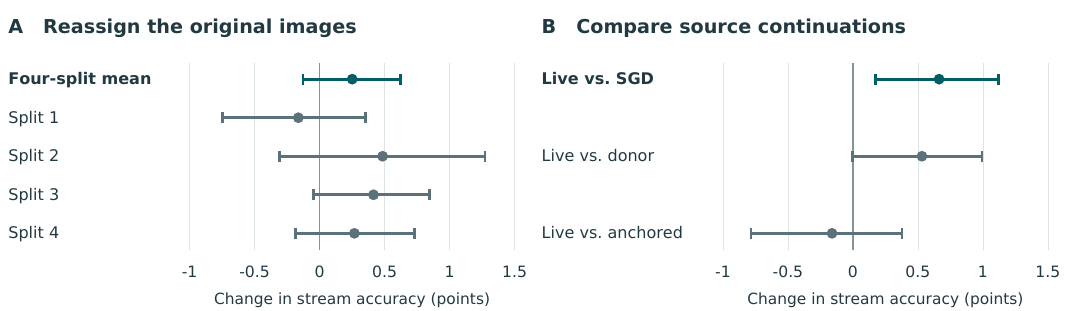}
\caption{Four-action linear experts with terminal source labels at twice the base learning rate. Each point is a difference in mean accuracy across deployment windows. Left, teacher minus ordinary-SGD continuation on each of four new digit-image assignments and their equally weighted mean (six fits, 80 matched target streams). Right, responsive teacher continuation minus each indicated alternative on the original image assignment (six independently trained teacher--student pairs, 128 target streams). Bars are pointwise 95\% intervals from paired resampling of fits and whole streams.}\label{fig:continuation-controls}\end{figure}

\section{Nonlinear experts and matched action menus}\label{app:relu-transfer}

\paragraph{What can a reset change?}
Each of four experts computes $z_e(x)=\operatorname{ReLU}(xW_e)V_e$, where $W_e$ is $65\times64$ and $V_e$ is $64\times10$. The input includes a constant coordinate, and a learned softmax router weights the expert logits. Protect freezes both matrices of the expert with the smallest cosine between its current-data and replay gradients for one window. Reset selects the expert with the lowest smoothed routing load, breaking ties by index. It zeros the output matrix $V_e$, the corresponding router column and the slot's load accumulator. The hidden weights remain available for learning new output weights. We evaluated this reset on four assignments of the same 1,797 digit images (partition seeds 718, 2718, 3718 and 4718), using the same six source seed blocks and 64 target streams (101000--101063) on each assignment. At the doubled rate, the paired-minus-shuffled gain in deployed accuracy ranged from $-0.10$ to $-0.05$ percentage points across assignments.

How much could a selector gain by adding Reset to Keep and Protect? On partition 718 at the doubled rate, we generated 1,024 further streams (135000--136023) under random Keep/Protect decisions. At each of 17 nonterminal checkpoints per stream, all three first actions shared future minibatches and one further Keep window. We used one half of the held-out raw images to choose the best action from each menu, then scored both choices on the other half. All transformed views of an image stayed together. We exchanged the halves and weighted the two estimates by the number of scoring images (144 or 143). Even with access to future branch outcomes for ranking, adding Reset improved mean two-window accuracy by only 0.029 percentage points [0.022, 0.036]. The interval resamples whole evaluation streams.

\subsection{Matching the expert architecture and maintenance menu}\label{app:bridge}

Earlier continuation experiments changed the architecture, available actions and relation between teacher and student training data together. The four-action linear teacher shared its student's source bank. The three-action ReLU teacher trained on a separate bank. To separate the menu and architecture comparisons, we crossed linear and ReLU experts with Keep/Protect/Reset and Keep/Protect/Split/Merge on digit partition 718. For ReLU experts, Split copies both matrices and divides the source expert's routing mass between the copies. Merge averages the corresponding matrices of the two selected experts and zeros both matrices and the router column of the released slot. Both expert gradients in that slot vanish until a subsequent intervention changes its weights.

Each cell used six teacher--student bank pairs, with 80 four-domain streams per bank. Teacher and student used disjoint source streams. A teacher learned from two-window outcomes under ordinary SGD. At each of eight student-source checkpoints we tried every first action, then replayed the same future minibatches under ordinary SGD or the frozen teacher. A uniformly sampled action advanced the source trajectory. The cells shared source images, minibatches, controller initializations and 1,500 fitting steps. Changing the menu could change subsequent states. We doubled each learner's base rates, giving expert/router steps of 0.96/0.30 for linear experts and hidden/output/router steps of 0.24/0.48/0.15 for ReLU. Table~\ref{tab:bridge-factorial} reports the deployed continuation effects by architecture and menu on the prespecified fresh target panel (224000--224127). Intervals resample paired fits and target streams separately.

\paragraph{Can a released ReLU slot recover?}
We repeated the four-action comparison with a Merge that retained the released expert's hidden matrix and cleared its output matrix. For the same incoming state, the two releases give identical immediate predictions. Their behavior diverges at the next update. On 96 target streams, the terminal-label, teacher-continuation students regrew the released output at the first SGD step after all 1,014 Merges with hidden weights retained and after none of 1,426 Merges with both matrices cleared. In the latter condition at least one slot had two zero matrices at 36.5\% of window ends, compared with 0\% under the recoverable release. These counts pool six independent fits and depend on the Merges each student selected.

Both teachers and students were fitted under their respective operator. Over all four labeling conditions, retaining the hidden matrix shifted the terminal-minus-two-window benefit of teacher continuation by $-0.19$ percentage points [$-0.62$, $0.21$], relative to clearing both matrices. The release choice therefore changed slot recovery in practice. Its effect on the continuation contrast remains uncertain on this panel. The architecture comparison concerns these particular learner--operator combinations.

\paragraph{Optimizer selection and timing.}
For the three-action linear learner, each of the 24 students and ordinary SGD selected a multiplier from $\{1,2,3,4\}$ on 32 validation streams (226800--226831). All selected $2\times$. Independent CPU replay of 16,000 validation and target deployments reproduced all actions and endpoint counts at $1\times$ and $2\times$. At $3\times$ and $4\times$, the largest CPU--GPU differences in a fit's mean target accuracy were 0.07 and 0.28 percentage points, respectively. Replay reproduced all 25 rate selections and the reported effect and interval on the fresh target streams (226000--226127).

On eight separate calibration streams (227800--227807), four timing rounds selected the largest ordinary workload within the student's measured time. Extra updates reused minibatches available in the window. We evaluated accuracy on 96 fresh streams (227000--227095) and measured target runtime in six randomized, interleaved rounds on 16 separate streams (227200--227215). We used an AMD Ryzen 7 9800X3D, pinned the process to logical CPU 7, and set OpenBLAS to one thread. We timed the complete online trajectory after a warm-up, excluding held-out scoring and controller fitting. We averaged within round over streams and, for maintenance, over all six fits before computing the quartiles. In a separate repeat with the workloads fixed, CPython 3.12.16, NumPy 2.3.5 and OpenBLAS 0.3.30 gave median times of 0.732 ms for maintenance (interquartile range 0.726--0.829) and 0.738 ms for ordinary SGD (0.728--0.825). Absolute times varied across runs, while the two workloads remained close within each run.

\section{Linear learner, maintenance operators, and training streams}\label{app:details}
Each linear expert returns class logits $W_e^\top x$ for an input $x$ that includes a bias coordinate. The router assigns weights $g=\mathrm{softmax}(R^\top x)$. The predicted class probabilities are the softmax of the weighted sum of expert logits. The four experts and router have 2,860 trainable parameters in total. The four-action controller has 364 parameters and acts once per window of 16 SGD updates.

\paragraph{Maintenance operators.}
Keep leaves all parameters trainable. Protect freezes one expert for the window, choosing the expert with the smallest cosine between the gradients on current and replay examples. The router continues to learn under every action. Split copies the expert with the highest mean routing weight on current examples into the other slot with the lowest historical usage. It copies the routing column, subtracts $\log 2$ from both gate biases, and divides the original slot's usage history equally between the two slots. Merge selects the pair with the smallest mean squared difference in logits on the decision minibatch. It averages the two expert matrices and the two router columns in the first slot and assigns it the pair's combined usage. It sets the expert weights, router column and usage of the second slot to zero.

\begin{figure}[htbp]\centering\includegraphics[width=.86\linewidth]{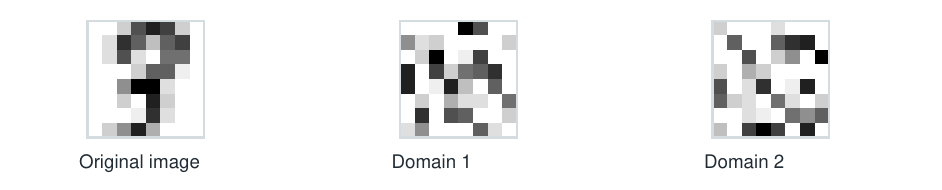}
\caption{A held-out digit three in its original arrangement and under the first two pixel permutations of six-domain target seed 1000. Each permutation rearranges every digit in that domain in the same way.}\label{fig:digit}
\end{figure}

\paragraph{Domains and examples.}
Each domain applies one fixed permutation to all 64 pixels of every digit (Figure~\ref{fig:digit}) \citep{digits}. Source streams visit four domains twice in eight windows. Each digit target stream visits six domains three times, switching abruptly at the window boundaries. We partition original images before applying permutations. Source training and scoring use 500 and 190 images, validation uses 280 and 130, and target evaluation uses 410 for training and 287 for scoring. The six pools are disjoint.

\paragraph{Predictor training.}
The original linear learner uses double precision and scales each pixel value $p$ to $p/8-1$. We initialize expert and router weights independently from zero-mean Gaussians with standard deviations 0.045 and 0.05, respectively. Their SGD learning rates are 0.48 and 0.15. Each minibatch contains 24 current examples drawn with replacement and eight replay examples drawn from a 96-item reservoir. During the first window the first eight current examples also fill the replay positions. At the end of each window, reservoir sampling incorporates all current draws, including repeats. Policies on the same stream use identical precomputed minibatches.

\paragraph{Controller inputs and training.}
The ten features are the mean cross-entropy on each of the current and replay portions, the maximum current mean routing weight and the minimum historical usage, the minimum and mean per-expert current--replay gradient cosines, the smallest pairwise mean squared difference in logits, the $\ell_1$ distance between current and replay mean routing weights, the historical usage of the busiest current expert, and the replay routing weight of the expert with the smallest gradient cosine. After each SGD step, historical usage updates as $h\leftarrow0.92h+0.08\bar g$, where $\bar g$ is the vector of mean routing weights across the minibatch. The cosine compares gradients in the same expert's weight coordinates, with $10^{-9}$ added to its denominator. We subtract each feature's source mean and divide by its source standard deviation plus $10^{-5}$. The controller fits the centered action scores in percentage points using 1,500 full-batch gradient steps of size 0.025 and weight decay 0.002 on both weight matrices.

\paragraph{Selection and implementation.}
Fixed rules and learning-rate multipliers were chosen on source-family validation streams. The original linear study used digit split seed 718. Appendix~\ref{app:map} maps each digit result to its experimental configuration. The digit deployment timings use one CPU core. We batch the nonlinear counterfactuals offline. OpenAI Codex assisted with implementation, execution, analysis and writing.

\subsection{Related approaches}
\citet{rollout} estimate action values by simulating continuations from a common state, then train a classifier to select an action. In structured prediction, LOLS distinguishes the policy that leads to a decision from the one that completes a trajectory after a candidate action. The resulting losses supply action-specific training costs \citep{lols}. Our experiments apply this distinction to an optimizer checkpoint. We can hold the learner state and future examples fixed, change how the expert pool is maintained after the first decision, and measure how that choice affects both action rankings and the controller trained from them. Table~\ref{tab:prior} compares the architectural decisions with those in related continual learners.

\begin{table}[htbp]\centering\small
\caption{Architectural decisions and their training signals. Each entry describes the method in its own experimental setting.}\label{tab:prior}
\begin{tabular}{p{.19\linewidth}p{.24\linewidth}p{.45\linewidth}}\toprule
Method & Decision & Feedback and resource constraints \\ \midrule
RCL \citep{rcl} & Filters added per layer & An actor--critic trades validation accuracy against the cost of growing the network for each new task.\\
ANML \citep{anml} & Activation gates & Gradients through sequential learning train a modulator of plasticity in a fixed architecture.\\
Lifelong-MoE \citep{lifelongmoe} & Expansion and freezing & Adds experts and gate dimensions for new language distributions, freezes old experts and gates, and regularizes the model's outputs.\\
D-MoLE \citep{dmole} & LoRA expert allocation and routing & Allocates experts across layers under a parameter budget. A gradient-based curriculum adjusts updates across modalities.\\
DES-MoE \citep{li2025desmoe} & Which experts to update & Tracks expert--domain associations to mask gradients and progressively freezes non-specialized parameters.\\
\citet{park} & Experts to merge and refresh & Merges the two most frequently selected experts and uses their combination to update the least frequently selected one.\\
Glial-MoE & Action on a fixed pool & A controller learns from held-out branch accuracy in the digit learner, or token loss in the language-model pilot, and acts on separate target streams.\\ \bottomrule
\end{tabular}\end{table}

\section{Sparse language-model protocol}\label{app:sparse}
\paragraph{Data and prediction task.}
The 648 documents comprise 216 standard-library Python files, 216 Kubernetes documentation pages and 216 English short stories by O.~Henry and the Brothers Grimm. Each domain contributes 72 documents to each of three disjoint pools for source training, validation and target deployment. The shorter experiment takes one crop per document. The longer experiment permits up to eight nonoverlapping training crops per document and uses the original evaluation crops. Each document stays within one pool and one role. Within each pool and domain, 36 documents supply updates, 18 rank branches and 18 score them independently. Each crop supplies 96 input positions and contributes the final 64 next-token predictions to the loss. We screen for exact repeated spans of 32 normalized words between files. The documents, including the target documents, may have appeared during pretraining. The \hyperref[app:materials]{experiment archive} contains the versioned source URLs, per-document hashes and deterministic corpus builder.

\phantomsection\label{app:materials}\paragraph{Reproducibility materials.}
The manuscript source package includes \nolinkurl{anc/experiments.tar.xz}. Start with the archive's \texttt{README.md} and \texttt{MANIFEST.sha256}. Under \texttt{strength/}, \nolinkurl{r5lm/data/} contains the corpus builder and document hashes, \nolinkurl{r6retention/} gives the stage-by-stage losses for Figure~\ref{fig:retention}, \nolinkurl{r6boundaries/} gives the single-action audit in Table~\ref{tab:lm-boundaries}, and \nolinkurl{r7paths/} contains the nine-path protocol and per-document losses for Table~\ref{tab:lm-paths}.

\paragraph{Trainable parameters and replay.}
With frozen last-block input $h_i$, base residual $b_i$, active expert set $S_i$ and native router weights $g_{ie}$ for token $i$, the residual passed to the final norm is
\[
 b_i + \sum_{e\in S_i}g_{ie}(h_iP)B_e .
\]
LoRA-FA fixes the down-projection and trains the up-projection \citep{zhang2023lorafa}. Here all 64 experts share one fixed Gaussian $2048\times8$ matrix $P$. Each expert has its own zero-initialized $8\times2048$ matrix $B_e$, giving 1,048,576 trainable parameters. The cached residual, projection and routing weights depend only on the frozen backbone. Precomputing them lets branches share exactly the same inputs. The adapter implementation packs these sparse weights into a dense matrix for its small residual update. The pretrained backbone retains its native top-eight expert selection. We test the optimizer with live moments and weight decay, checking that a protected expert's parameter, both moments and step counter stay fixed and that its first update after resumption agrees with a reference AdamW optimizer.

To check the cached implementation, we also injected an independently computed expert residual into the live pretrained model and ran its native final normalization and language-model head. We compared the two implementations at zero and nonzero adapter weights on eight source documents per domain. Across the six domain/weight comparisons, the largest mean absolute token-loss discrepancy was $1.55\times 10^{-6}$ nats and the largest relative gradient $\ell_2$ discrepancy was $1.41\times10^{-4}$. Skipping AdamW updates on a protected adapter preserved all four state tensors exactly in the optimizer unit test. Through the first resumed step, the largest absolute parameter discrepancy from PyTorch AdamW was $4.77\times10^{-7}$.

For the longer study we verified the cache again on its larger training crop bank. Across six domain/weight comparisons the largest mean absolute token-loss discrepancy was $7.44\times10^{-6}$ nats and relative gradient discrepancy was below $1.46\times10^{-4}$. The 24 target streams averaged 96 distinct training documents and 15,381 distinct scored positions among 16,384 token exposures. The corresponding averages in the short study were about 30 documents and 1,949 distinct positions among 2,048 exposures.

\paragraph{Labels and independent deployment.}
The opening segment always uses ordinary updates. The controller acts at the three remaining segment boundaries. At each source checkpoint on an ordinary-update trajectory, we clone the trainable weights, step counts and moments for all three branches. The data order and learning rate are fixed. Each branch takes its assigned action for one segment and uses ordinary AdamW afterwards. Its two possible labels are the loss at the end of the intervention and the loss at the end of the stream, each averaged over the domains encountered through the intervention. A regularized linear predictor takes eight statistics of routing traffic plus the segment index and returns a score for each candidate action. The incoming traffic comes from the first minibatch of the segment. The sixteen expert indices targeted by Half and Protect depend only on the preceding segment's routing mass. Earlier adapter updates can alter predictions, losses and optimizer moments, while every subsequent routing observation stays fixed for the same text order. We fit separate predictors at each candidate learning rate. A control reassigns the complete vector of terminal outcomes between source states at the same decision index. The short-horizon, terminal-horizon and shuffled-label predictors each act autonomously on their own target histories.

For the checkpoint audit we branch from states actually reached by the terminal-label controller, holding its incoming state and future data fixed. We rank actions by their mean loss across the seen domains using three ranking documents per domain. We score the selected action on three other documents per domain. The reference gain is the loss under Keep minus the loss under that selected action. It can be negative on the independently scored documents. Deployment comparisons instead average seen-domain loss at the four segment ends of each policy's own training trajectory. An improvement has positive sign when expressed as comparator loss minus controller loss.

\paragraph{Rates, horizons and uncertainty.}
Each source fit used eight independent draws of domain order and minibatches, with three reached checkpoints per draw. Each policy selected one common rate across its fits on twelve validation streams. All six policies selected the lower endpoint of the rate grid in both searches, 0.0005 in the short protocol and 0.000125 in the longer protocol. The other candidates were 0.002 and 0.008 in both searches, with 0.0005 also in the longer search. The frozen reference used no updates. The longer experiment changed training exposure, crop diversity, the rate grid and the stream draws together. Each column of Table~\ref{tab:lm} compares paired policies within one protocol.

\paragraph{Following the returning domain.}
For each target stream we extracted the first domain's held-out loss at all four endpoints from its original deployment record. All four scores use the same three scoring documents for that domain. We first subtract within stream and then average the paired differences. This measures the net loss change while the domain is absent. Estimating the cost of leaving it would require a comparison with continued training on that domain. Every policy begins with ordinary AdamW at the same selected rate, so the end of the first segment is an identical reference point. At 128 updates the three domain identities occurred first eight times each. Their mean pre-return changes under ordinary AdamW were $-0.57$, $-0.11$ and $-1.65$ thousandths of a nat for Python, fiction and documentation, respectively. All three domain-specific intervals include zero. The pooled trajectory in Figure~\ref{fig:retention} weights streams equally.

In the separate 16-update protocol, ordinary AdamW increased the absent domain's loss by 0.92 thousandths of a nat per token on average [$-0.41$, 2.26], with increases on 17 of 24 streams. Fixed Protect changed this increase by $-0.81$ [$-1.75$, 0.09] relative to ordinary updates. The protocols differ in crops, rates and stream draws as well as duration. The \hyperref[app:materials]{trajectory files} give means and paired intervals for both protocols. These descriptive analyses were specified after the original deployment experiment. Their intervals condition on the document pools and exclude uncertainty from resampling corpora or selecting the learning rates.

\paragraph{What did the controller observe after acting?}
At both later boundaries on all 24 longer streams, at least two controller fits had already taken different actions. Within each stream, all three still received exactly the same vector of nine inputs at each boundary. The model code computes this vector from fixed routing features and segment position. Thus the language-model policy can respond to input-domain traffic, while its own interventions affect the learning state through a channel that its observations do not measure. The digit controller also observes loss and gradient diagnostics, which can change after an intervention.

\subsection{Two actions before the first domain returns}\label{app:lm-paths}
We fixed the analysis plan before generating outcomes for the nine paths. The earlier three-document trajectories from these same 24 streams had informed the question. We kept every stream, including those on which ordinary AdamW had improved the first domain. Both actions used the original validation-selected learning rate of 0.000125 and the original minibatch order. Every branch inherited its parent's adapter weights, both AdamW moments and per-expert step counters. We branched three ways after $A$ and three ways again from each resulting end of $B$. During $B$ the candidate experts came from traffic on $A$. During $C$ they came from traffic on $B$.

Write $L_D^\pi(j)$ for the mean loss on domain $D$ at the end of segment $j$ under path $\pi$, and let $k$ denote Keep at both decisions. Retention gain and new-domain costs on a given panel are
\[
  G_A^\pi=L_A^k(3)-L_A^\pi(3),\qquad
  C_B^\pi=L_B^\pi(2)-L_B^k(2),\qquad
  C_C^\pi=L_C^\pi(3)-L_C^k(3).
\]
The initial loss on $A$ is shared, so $G_A^\pi=F_A(k)-F_A(\pi)$. It can be positive either by preventing a loss increase or by improving $A$ further. To isolate measured deterioration we also compute the difference in positive forgetting, $\max(F_A(k),0)-\max(F_A(\pi),0)$, before averaging streams. Each reported cost refers to the endpoint at which its domain was trained.

The independent selection maximizes $G_A$ among nine paths on the ranking panels. Its constrained version considers paths with both $C_B\leq 0$ and $C_C\leq 0$ on those panels. In the scoring-panel comparisons we apply the same operations using the scoring documents. Exact ties favor ordinary training first, then the action order Keep, Half, Protect at each decision. Each quantity is computed per stream and then averaged. Intervals resample paired whole streams 10,000 times, conditioning on one model, the document pools and the learning rate. The three observed controller fits are held fixed for their comparison.

On the enlarged 18-document scoring panels ordinary AdamW gave mean $F_A=-0.493$ [$-0.851$, $-0.153$] thousandths of a nat per token, with increased loss on seven streams. Figure~\ref{fig:retention} used three scoring documents per domain and found increases on twelve of the same 24 streams. The counts describe their respective panels. The positive part of $F_A$ under ordinary AdamW averaged 0.146 [0.055, 0.255] on the larger panel.

Ranking paths for $A$ alone gave a mean new-domain cost $(C_B+C_C)/2$ of 0.734 [0.382, 1.133] on independent scoring documents. The corresponding hindsight selection cost 0.667 [0.284, 1.080]. Imposing both constraints on the ranking documents gave a held-out $A$ gain of $-0.012$ [$-0.099$, 0.087] and a mean new-domain cost of $-0.020$ [$-0.075$, 0.026]. On six of 24 streams at least one constraint failed on the scoring documents. The pre-existing controller chose its two actions from routing summaries alone. Scored on the enlarged panel, its mean new-domain cost was 0.391 [0.216, 0.578].

The \hyperref[app:materials]{archive} contains per-document outcomes and the path chosen for each stream. We checked the replay against 2,448 endpoint values from the original deployment and branch records on their three-document panels. The largest absolute difference was below $4\times10^{-7}$ nats per token. A second GPU run reproduced every stored per-document loss exactly.

\subsection{One action at each reached language-model checkpoint}\label{app:lm-boundaries}
Table~\ref{tab:lm-boundaries} uses the original small panels at all three boundaries in the 128-update protocol. Each row tries every action from the states reached by the deployed terminal-label controllers. The branch uses the prescribed action for the entering segment, ordinary AdamW for any later segments, and scores final loss averaged equally over the domains seen at the intervention. At the last boundary the intervention runs to the end of the stream. The reference chooses on the ranking documents and evaluates on different documents. The ceiling allows the choice to use the scoring documents themselves.

\begin{table}[htbp]\centering\small
\caption{Terminal gain over Keep from changing one decision. All rows use three ranking and three independent scoring documents per domain. Entries are means [pointwise 95\% interval] in thousandths of a nat per token. Positive values indicate lower loss than Keep for the same incoming state.}\label{tab:lm-boundaries}
\begin{tabular}{@{}llcc@{}}\toprule
Entering segment & Domains scored & Independent reference & Scoring-panel ceiling \\ \midrule
$B$ & $A,B$ & $-0.285$ [$-0.509$, $-0.069$] & 0.178 [0.059, 0.320] \\
$C$ & $A,B,C$ & $-0.085$ [$-0.371$, 0.120] & 0.275 [0.121, 0.491] \\
Return to $A$ & $A,B,C$ & $-0.293$ [$-0.522$, $-0.104$] & 0.159 [0.055, 0.293] \\ \bottomrule
\end{tabular}\end{table}

All three fits follow the same ordinary-update prefix at the first boundary. The later rows contain 51 and 62 distinct stream/preceding-action-sequence pairs, respectively. We give every fit and stream equal weight, keep branches paired, and resample streams and source fits separately. At the first switch we also ranked the initial action by the final loss on $A$ and $B$ using all 18 ranking documents per domain and scored it on all 18 scoring documents per domain. The independent gain over Keep was $-0.000050$ nats per token [$-0.000171$, 0.000048]. The scoring-panel ceiling was 0.000083 [0.000036, 0.000139], below the 0.005-nat gain we had specified as grounds to invest in a more complex controller for this setting. We specified that check after examining the shorter run and before examining the longer target outcomes. A single action's terminal gain under a fixed continuation and a full policy's mean gain across segment ends answer different questions. The three ceilings in the table cannot be added to bound deployment performance.

\clearpage
\paragraph{Final loss across text domains.}
\begin{table}[htbp]\centering\small
\caption{Final loss by text domain after the 128-update stream and the return to the first domain. Means give each of 24 target streams equal weight. The learned controller is averaged over three source fits. Lower loss in nats per token is better. Table~\ref{tab:lm} instead averages the domains seen at each of four segment ends.}\label{tab:lm-domain}
\begin{tabular}{@{}lrrrr@{}}\toprule
Method & Python & Documentation & Fiction & Mean \\ \midrule
Frozen pretrained model & 1.28942 & 2.26186 & 2.47002 & 2.00710 \\
Ordinary AdamW & 1.28936 & 2.25268 & 2.46948 & 2.00384 \\
Always Protect & 1.28921 & 2.25695 & 2.46961 & 2.00526 \\
Always Half & 1.28939 & 2.25483 & 2.46944 & 2.00455 \\
Terminal-label controller & 1.28936 & 2.25502 & 2.46959 & 2.00466 \\
\bottomrule\end{tabular}
\end{table}

The terminal ordinary-minus-frozen loss reduction was largest in the technical documents, at 0.00918 nats per token [0.00657, 0.01198]. The corresponding reductions in code and fiction were 0.00007 [$-0.00112$, 0.00137] and 0.00054 [$-0.00091$, 0.00195]. The gain in aggregate loss is compatible with little change in either of the latter domains.
\paragraph{GPU cost of collecting labels and acting online.}
All language-model runs used one RTX 5090 with PyTorch 2.11.0 (CUDA 13.0), Transformers 5.13.0 and the native grouped matrix-multiplication expert backend. Shared backbone feature extraction took 3.10 s for the short crop bank and 11.76 s for the longer one. After extraction, collecting all source action outcomes across fits and rates took 4.46 s and 34.92 s, respectively. These are observed elapsed times with frozen-prefix reuse. The longer protocol also spent 45.38 s on validation deployments, 49.60 s on target deployments and branch audits, and 5.23 s on the larger document-panel check. These offline costs are excluded from deployment latency.

For online timing each input ran through the entire frozen backbone. We included the adapter forward pass, gradient, AdamW update and, for the learned policy, routing summaries and action selection. Timing excluded tokenization and held-out scoring. Eight validation timing pairs selected the nearest whole-number ordinary workload, 16 or 128 steps in the two protocols. Sixteen separate target pairs per protocol then measured the realized times, with methods interleaved. Median [interquartile range] seconds per stream for maintenance and ordinary adaptation were 0.391 [0.390, 0.392] and 0.390 [0.389, 0.394] at 16 updates and 3.165 [3.141, 3.242] and 3.158 [3.149, 3.183] at 128 updates. A separate synchronized profile attributed 7.04 ms per 128-update stream to collecting traffic summaries and selecting actions. The timing process peaked at 15.38 GB allocated (16.53 GB reserved), including resident tensors used by the experiment harness. These figures cover single-GPU adapter updates with a frozen router.

\subsection{Value of additional observations}\label{app:adapter-information}
\noindent\emph{Proof of Proposition~\ref{prop:adapter-information}.}
For each $a$, set $D_a=m_a(X,Z)-\min_b m_b(X,Z)\geq 0$. By the tower property,
\[
 R(X)-R(X,Z)
   = \mathbb E\!\left[\min_{a\in\mathcal A}\mathbb E[D_a\mid X]\right]\geq 0.
\]
The outer expectation is zero exactly when the conditional minimum is zero for almost every $x$. Since $\mathcal A$ is finite, this happens exactly when some $a_x$ satisfies $\mathbb E[D_{a_x}\mid X=x]=0$. Nonnegativity then gives $D_{a_x}=0$ almost surely conditional on $x$, so $a_x$ is optimal for almost every compatible $z$. Conversely, such a common minimizer makes the conditional minimum zero. A fixed ordering of the actions resolves ties measurably.\hfill\rule{.55em}{.55em}

For the same checkpoint distribution, action menu and endpoint, Keep is always available and every selected branch incurs loss at least $\min_a L_a$. Hence
\[
  0\le R(X)-R(X,Z)\le \mathbb E\bigl[L_{\mathrm{Keep}}-\min_{a\in\mathcal A}L_a\bigr].
\]
The right-hand side allows the choice to use realized branch losses. On the empirical distribution of a fixed scoring panel it is the corresponding hindsight gain over Keep. Applying the bound to new streams or a different endpoint requires the corresponding loss distribution.

\end{document}